\documentclass[conference]{IEEEtran}
\usepackage[T1]{fontenc}
\usepackage[utf8]{inputenc}
\usepackage{cite,amsmath,amssymb,graphicx,booktabs,xcolor,url}
\usepackage[hidelinks]{hyperref}
\newcommand{\gmr}{\textsc{GeoModRank}}
\begin{document}
\title{\gmr{}: A Controlled Study of Self-Supervised Spatial Embeddings for Multimodal Geospatial Interpolation}
\author{\IEEEauthorblockN{Ocheme Anthony Ekle}
\IEEEauthorblockA{\textit{Department of Computer Science}\\ \textit{Tennessee Technological University}\\ Cookeville, TN, USA\\ oaekle42@tntech.edu}}
\maketitle
\begin{abstract}
Self-supervised embeddings of geographic regions are increasingly used as general-purpose inputs for environmental and health prediction, but it is often unclear how much of their benefit comes from learning. We study this question in a synthetic setting where the data-generating process and the irreducible noise are known. We present \gmr{}, a modality-aware graph neural network trained by masked reconstruction with a Laplacian smoothness term, and evaluate its embeddings on region-level interpolation over 20 independently generated datasets. \gmr{} with a ridge regressor outperforms inverse distance weighting, $k$-nearest neighbors, and kernel regression on coordinates, and its error is within 2\% of the noise floor. This advantage does not isolate the effect of learning. A ridge regressor on the raw features and their neighborhood means matches \gmr{}, and so does the same network with random, untrained weights. When whole spatial clusters are held out, the neighborhood-mean baseline is significantly better than \gmr{}. Coordinate-only baselines therefore overstate the value of learned spatial embeddings when the embeddings also see covariates. We recommend three inexpensive controls for such studies: feature-aware baselines, untrained encoders, and spatially blocked splits. Code and data generators are public.
\end{abstract}

\section{Introduction}
Environmental and population health outcomes depend on geography, human behavior, and environmental context~\cite{dominici2025}. The data are spatial, multimodal, and incomplete. Geospatial foundation models address this setting by learning region embeddings that transfer across tasks. The Population Dynamics Foundation Model~\cite{agarwal2024pdfm} and SatCLIP~\cite{klemmer2025satclip} are recent examples.

A common way to test such embeddings is to predict a held-out regional variable and compare with interpolation from coordinates. This comparison has a weakness. The embeddings are computed from covariates, while the interpolators see only location. A gain may then come from the covariates, from spatial averaging inside the network, or from self-supervised training, and the comparison cannot tell which.

We separate these sources in a controlled setting. We generate synthetic regions with three feature modalities, missing entries, and targets whose noise level is known. We then train \gmr{}, a graph neural network (GNN) with modality-specific encoders and a masked reconstruction objective, and compare it with baselines that receive the same inputs. Our contributions are:
\begin{itemize}
\item \textbf{A controlled benchmark.} A seeded generator for multimodal regional data with a known noise floor, which shows how much error any method could still remove.
\item \textbf{\gmr{}.} A modality-aware self-supervised GNN that combines masked reconstruction with Laplacian smoothness.
\item \textbf{An attribution study.} Over 20 datasets, \gmr{} beats common coordinate-only interpolators but not a linear model on neighborhood-averaged features, and training adds no detectable gain over random weights with all labels.
\end{itemize}

\section{Related Work}
\textbf{Spatial interpolation.} Classical methods predict from nearby observations~\cite{tobler1970}, including inverse distance weighting (IDW)~\cite{shepard1968}, nearest neighbors~\cite{cover1967}, kernel regression~\cite{nadaraya1964}, and Gaussian processes~\cite{rasmussen2006}. Graph-based models extend this idea: kriging convolutional networks~\cite{appleby2020kcn} and IGNNK~\cite{wu2021ignnk} learn to interpolate over spatial graphs, and PE-GNN~\cite{klemmer2023pegnn} adds learned positional encodings.

\textbf{Self-supervised learning.} Masked reconstruction is effective for text~\cite{devlin2019bert}, images~\cite{he2022mae}, and graphs~\cite{hou2022graphmae}. \gmr{} applies it to multimodal regional features.

\textbf{Simple controls.} Removing the nonlinearities from a graph convolutional network often costs little accuracy~\cite{wu2019sgc}, and randomly initialized graph encoders can already give useful features~\cite{velickovic2019dgi}. In spatial data, random splits can also give optimistic error estimates, which motivates blocked validation~\cite{roberts2017blocking}. We bring these controls together for geospatial embeddings.

\textbf{Evolving graphs.} Regional conditions also change over time, which links this setting to dynamic graphs~\cite{ekle2024survey}. In graph streams, decayed PageRank updates track changes in node importance~\cite{ekle2024decayrank,ekle2025adaptive}, and sketching scales edge-level scoring to high-volume data~\cite{ekle2025graphsketch}. We study a static graph and leave temporal change to future work.

\begin{figure*}[t]
\centering
\includegraphics[width=.92\textwidth]{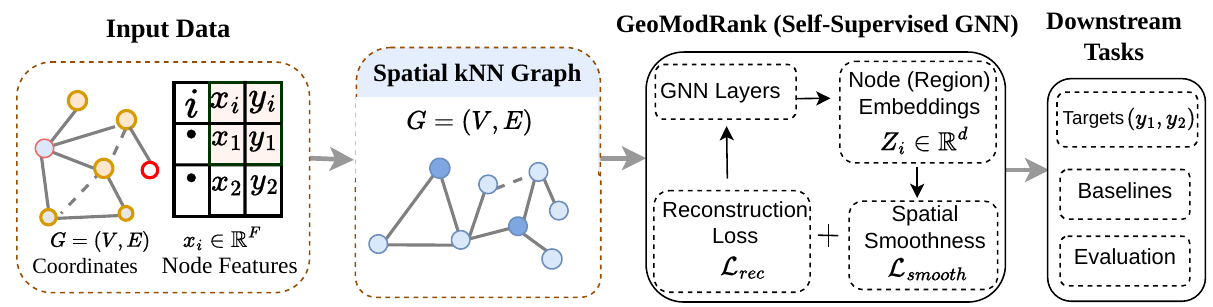}
\caption{\textbf{\gmr{} framework.} Region coordinates define a $k$-nearest-neighbor graph. A self-supervised GNN reconstructs masked multimodal features under a smoothness penalty, and the resulting embeddings are used for downstream interpolation.}
\label{fig:framework}
\end{figure*}

\section{Synthetic Benchmark}\label{sec:data}
Each dataset has $N=2000$ regions. Coordinates $s_i=(a_i,b_i)$ come from a mixture of $K=10$ Gaussians with centers drawn uniformly from $[-5,5]^2$ and standard deviation 0.8. $K$-means assigns each region to one of ten groups, $\mathrm{state}(i)$, and each group has a shift $\delta\sim\mathcal{N}(0,0.6^2)$. The spatial signal is the smooth field $f(s)=\sin(0.5a)+\cos(0.5b)$.

Three modalities are observed. \emph{Climate} (8 features) is $f$ plus noise with standard deviation 0.3. \emph{Pollution} (6 features) is $1.1f$ plus noise of 0.4. \emph{Socio-demographic} (10 features) is the group shift $\delta$ plus noise of 0.5. Entries are missing completely at random at rates of 5\%, 30\%, and 20\%, respectively. Missing entries are set to zero and recorded in masks. With $\bar{c}_i,\bar{p}_i,\bar{q}_i$ as the means of the climate, pollution, and socio-demographic features after zero-filling, the targets are
\begin{equation}
\begin{aligned}
y_1&=f+0.3\bar{c}+0.2\bar{p}+0.15\,\delta+\varepsilon_1,\\
y_2&=0.6f+0.4\bar{q}+0.1\bar{c}-0.1\,\delta+\varepsilon_2,
\end{aligned}
\end{equation}
with $\varepsilon_1,\varepsilon_2\sim\mathcal{N}(0,0.5^2)$. No method can be expected to have an RMSE below about 0.5. We call this the \emph{noise floor} and report its realized value on each test set.

\section{\gmr{}}\label{sec:method}
Fig.~\ref{fig:framework} shows the framework. Let $G=(V,E)$ be the directed graph that links each region to its $k=10$ nearest neighbors. Region $i$ has features $x_i^{(m)}$ and observation masks $o_i^{(m)}$ for each modality $m\in\{c,p,s\}$. Standardized coordinates are appended to every modality as two additional observed features.

\textbf{Corruption.} At each step, every observed entry is masked with probability $\rho=0.3$. With $r_i^{(m)}$ as the indicator of masked entries, the corrupted input is $\tilde{x}_i^{(m)}=x_i^{(m)}\odot(1-r_i^{(m)})$.

\textbf{Encoder.} Each modality has its own two-layer MLP $\phi_m$ with 64 outputs. The outputs are concatenated, projected to 192 dimensions, and passed through two GraphSAGE layers~\cite{hamilton2017sage}:
\begin{equation}
h_i^{(\ell+1)}=\sigma\Big(W_1^{(\ell)}h_i^{(\ell)}+W_2^{(\ell)}\,\tfrac{1}{|\mathcal{N}(i)|}\!\sum_{j\in\mathcal{N}(i)}\!h_j^{(\ell)}\Big),
\end{equation}
where $\mathcal{N}(i)$ is the set of regions with an edge into $i$ and $\sigma$ is the GELU function. A final linear layer gives the embedding $z_i\in\mathbb{R}^{192}$, which is split into one 64-dimensional block per modality.

\textbf{Objective.} An MLP decoder per modality maps the block $z_i^{(m)}$ to a reconstruction $\hat{x}_i^{(m)}$. With $\Omega_m$ as the entries that are observed and masked, the loss is
\begin{equation}
\mathcal{L}=\sum_m\frac{1}{|\Omega_m|}\!\sum_{(i,k)\in\Omega_m}\!\!\big(\hat{x}_{ik}^{(m)}-x_{ik}^{(m)}\big)^2+\frac{\lambda}{|E|}\!\sum_{(i,j)\in E}\!\lVert z_i-z_j\rVert_2^2 .
\end{equation}
We use $\lambda=10^{-3}$, dropout of 0.1, and Adam with a learning rate of $10^{-3}$ and weight decay of $10^{-5}$ for 100 full-batch epochs. Training is transductive: it uses the features of all regions but no labels. Embeddings are then computed from the uncorrupted features.

\begin{table*}[t]
\caption{Test RMSE (Mean $\pm$ Standard Deviation over 20 Datasets; Lower Is Better). Best Mean in Bold.}\label{tab:main}
\centering
\begin{tabular}{l cc cc}
\toprule
 & \multicolumn{2}{c}{Random split} & \multicolumn{2}{c}{Blocked split}\\
\cmidrule(lr){2-3}\cmidrule(lr){4-5}
Method & $y_1$ & $y_2$ & $y_1$ & $y_2$\\
\midrule
\multicolumn{5}{l}{\emph{Coordinates only}}\\
Training mean & 1.391\,{\scriptsize$\pm$0.184} & 0.810\,{\scriptsize$\pm$0.090} & 1.431\,{\scriptsize$\pm$0.426} & 0.807\,{\scriptsize$\pm$0.179}\\
IDW & 0.603\,{\scriptsize$\pm$0.026} & 0.548\,{\scriptsize$\pm$0.023} & 1.081\,{\scriptsize$\pm$0.346} & 0.671\,{\scriptsize$\pm$0.124}\\
$k$-NN & 0.535\,{\scriptsize$\pm$0.016} & 0.518\,{\scriptsize$\pm$0.018} & 0.883\,{\scriptsize$\pm$0.252} & 0.613\,{\scriptsize$\pm$0.093}\\
Kernel regression (NW) & 0.528\,{\scriptsize$\pm$0.015} & 0.514\,{\scriptsize$\pm$0.016} & 0.935\,{\scriptsize$\pm$0.249} & 0.644\,{\scriptsize$\pm$0.112}\\
Kernel ridge & 0.515\,{\scriptsize$\pm$0.015} & 0.509\,{\scriptsize$\pm$0.018} & 0.674\,{\scriptsize$\pm$0.209} & 0.574\,{\scriptsize$\pm$0.086}\\
\midrule
\multicolumn{5}{l}{\emph{Features + coordinates}}\\
Kernel ridge & 0.524\,{\scriptsize$\pm$0.015} & 0.505\,{\scriptsize$\pm$0.019} & 0.549\,{\scriptsize$\pm$0.057} & 0.537\,{\scriptsize$\pm$0.094}\\
Gradient-boosted trees & 0.536\,{\scriptsize$\pm$0.017} & 0.514\,{\scriptsize$\pm$0.017} & 0.615\,{\scriptsize$\pm$0.122} & 0.546\,{\scriptsize$\pm$0.050}\\
Ridge & 0.524\,{\scriptsize$\pm$0.015} & 0.504\,{\scriptsize$\pm$0.018} & 0.526\,{\scriptsize$\pm$0.022} & 0.511\,{\scriptsize$\pm$0.023}\\
Ridge + neighborhood means & \textbf{0.510}\,{\scriptsize$\pm$0.016} & 0.501\,{\scriptsize$\pm$0.017} & \textbf{0.511}\,{\scriptsize$\pm$0.016} & \textbf{0.508}\,{\scriptsize$\pm$0.022}\\
\midrule
\multicolumn{5}{l}{\emph{Embeddings + ridge}}\\
\gmr{} & 0.514\,{\scriptsize$\pm$0.018} & 0.505\,{\scriptsize$\pm$0.016} & 0.556\,{\scriptsize$\pm$0.072} & 0.536\,{\scriptsize$\pm$0.063}\\
\quad untrained (random weights) & 0.516\,{\scriptsize$\pm$0.018} & 0.502\,{\scriptsize$\pm$0.017} & 0.543\,{\scriptsize$\pm$0.039} & 0.522\,{\scriptsize$\pm$0.032}\\
\quad no graph & 0.521\,{\scriptsize$\pm$0.014} & 0.507\,{\scriptsize$\pm$0.020} & -- & --\\
\quad no smoothness term & 0.515\,{\scriptsize$\pm$0.018} & 0.504\,{\scriptsize$\pm$0.017} & -- & --\\
\quad no coordinates & 0.512\,{\scriptsize$\pm$0.017} & \textbf{0.500}\,{\scriptsize$\pm$0.017} & -- & --\\
\midrule
Noise floor (oracle) & 0.504\,{\scriptsize$\pm$0.014} & 0.496\,{\scriptsize$\pm$0.016} & 0.503\,{\scriptsize$\pm$0.014} & 0.501\,{\scriptsize$\pm$0.021}\\
\bottomrule
\end{tabular}
\end{table*}

\section{Evaluation Protocol}\label{sec:protocol}
\textbf{Splits.} The \emph{random} split assigns 70\%, 10\%, and 20\% of the regions in each group to training, validation, and test. The \emph{blocked} split holds out two whole groups for testing and one for validation, so test regions lie mostly away from labeled ones.

\textbf{Baselines.} \emph{Coordinate-only} methods are the training mean, IDW with power 2, distance-weighted $k$-NN, Nadaraya--Watson kernel regression, and kernel ridge regression. \emph{Feature-aware} methods receive the same inputs as \gmr{}, namely the zero-filled features and the coordinates: kernel ridge regression, gradient-boosted trees, and ridge regression. The last baseline, \emph{ridge + neighborhood means}, also receives the one-hop and two-hop averages of these inputs over the same graph. It requires no pretraining.

\textbf{Embeddings.} All embeddings use a ridge regressor. We compare \gmr{} with four variants: the same network with random initial weights and no training, and versions trained without message passing, without the smoothness term, and without coordinates.

\textbf{Statistics.} We generate 20 datasets with different seeds. Each seed changes the data, split, and initialization. Hyperparameters of the predictors are selected on validation RMSE. We compare \gmr{} with every other method using paired Wilcoxon signed-rank tests over the 20 datasets, with Holm correction across the 42 comparisons in Table~\ref{tab:main} (the training mean is excluded). \emph{Significant} means a corrected $p<0.05$.

\textbf{Implementation.} The results come from a NumPy implementation of the model whose gradients were verified by finite differences. It follows the architecture and hyperparameters of our PyTorch Geometric~\cite{fey2019pyg} implementation. Both are available at \url{https://github.com/EkleTony/healthy-climate-ssl}.

\section{Results}\label{sec:results}
\subsection{Comparison with Coordinate-Only Baselines}
On random splits, \gmr{} has a lower RMSE than IDW, $k$-NN, and Nadaraya--Watson regression on both targets (Table~\ref{tab:main}). It wins on at least 18 of the 20 datasets in every one of these comparisons, and all are significant. Relative to Nadaraya--Watson, the mean reduction is 2.6\% on $y_1$ and 1.8\% on $y_2$. On its own, this result would suggest that the embeddings capture structure beyond location.

Two observations weaken that reading. First, kernel ridge regression on coordinates is not significantly different from \gmr{} on either target. Second, \gmr{} is already within 2\% of the noise floor (0.514 against 0.504 on $y_1$, and 0.505 against 0.496 on $y_2$), so little room remains to separate strong methods.

\subsection{Comparison with Feature-Aware Baselines}
Plain ridge regression on the raw features is worse than \gmr{} on $y_1$ and not significantly different on $y_2$. Adding neighborhood means removes the gap on $y_1$: this baseline has the lower mean RMSE on both targets (0.510 and 0.501), although neither difference is significant after correction. A linear model with fixed spatial averaging therefore does at least as well as the pretrained GNN here.

\subsection{What Does Training Contribute?}
The untrained network performs as well as the trained one. The trained model wins on 14 of 20 datasets for $y_1$ and on 6 of 20 for $y_2$, and neither difference is significant. Pretraining does reduce the reconstruction loss, but this progress does not carry over to the downstream task.

The ablations point to spatial averaging as the useful component. Removing message passing significantly raises the error on $y_1$, from 0.514 to 0.521, but not on $y_2$. Removing the smoothness term has no detectable effect. Removing the coordinates does not hurt, and on $y_2$ it significantly lowers the error.

\subsection{Blocked Splits}
Holding out whole groups changes the ranking. Coordinate-only methods degrade sharply, because test regions have few labeled neighbors; for example, the RMSE of $k$-NN on $y_1$ rises from 0.535 to 0.883. \gmr{} is significantly better than all of them. However, ridge regression on neighborhood means is significantly better than \gmr{} on both targets and stays within 2\% of the noise floor. \gmr{} also varies more across datasets, with a standard deviation of 0.072 on $y_1$ against 0.016 for this baseline. One possible reason is that 192 correlated embedding dimensions leave the ridge regressor more ways to extrapolate badly.

\subsection{Fewer Labels}
\begin{figure}[t]
\centering
\includegraphics[width=\columnwidth]{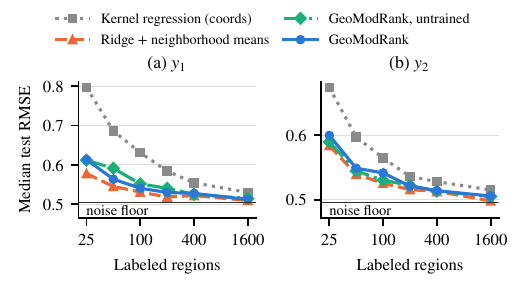}
\caption{\textbf{Effect of label budget} on the random split: median test RMSE over 20 datasets. The horizontal line is the noise floor.}
\label{fig:budget}
\end{figure}

Pretraining is often motivated by label scarcity. Fig.~\ref{fig:budget} reduces the number of labeled regions, with one fifth of each budget used for validation. \gmr{} keeps its lead over Nadaraya--Watson regression at every budget. The trained network has a small advantage over the untrained one on $y_1$ with 100 to 200 labels (uncorrected $p=0.011$ and $0.027$), and no consistent advantage on $y_2$. Neighborhood means remain competitive throughout. This analysis is exploratory.

\section{Discussion}
\textbf{Recommendations.} A study that evaluates geospatial embeddings can add three controls at low cost: (1) baselines that use the same covariates as the encoder, including their neighborhood means; (2) the same encoder with random weights; and (3) spatially blocked splits. In our setting, each control changed the conclusion that the coordinate-only comparison would have supported.

\textbf{Limitations.} The benchmark favors simple methods. The targets are almost linear in the features and in one smooth field, the noise is high, and entries are missing at random rather than in spatial patterns. Masks gate the loss but are not encoder inputs, so a zero-filled entry can be confused with a true zero. The targets also use zero-filled means, which may favor methods that see those features. Learned representations may help more when interactions are nonlinear, when modalities are high-dimensional, such as imagery, or when pretraining uses many more regions than the downstream task. We test one architecture with one set of pretraining hyperparameters, and we do not evaluate real data. Our results show that the usual comparison can mislead, not that self-supervised geospatial embeddings lack value.

\section{Conclusion}
\gmr{} improves on common coordinate-based interpolators, but in this benchmark the gain comes from access to covariates and from spatial averaging rather than from self-supervised training. A ridge regressor on neighborhood means matches it on random splits and outperforms it when whole regions are held out. Future work will apply the same controls to real environmental and health data, to nonlinear targets, and to larger pretraining sets. It will also consider evolving regional graphs, where decay-based updates~\cite{ekle2025adaptive} are a natural starting point.

\section*{Acknowledgment}
An earlier version of \gmr{} was developed for a postdoctoral research evaluation on AI for climate adaptation. The author thanks its reviewer for suggesting a raw-feature baseline. The author used AI tools (ChatGPT and Claude) for code refactoring, the NumPy implementation, additional experiments, and drafting and editing the text. The author reviewed the content and takes full responsibility for it.

\bibliographystyle{ieeetr}
\bibliography{refs}

@article{dominici2025,title={Integrating environmental health in the {AI} era: An urgent imperative},author={Dominici, Francesca and Vartziotis, Tina},journal={Harvard Data Science Review},volume={7},number={4},year={2025}}

@article{agarwal2024pdfm,title={General geospatial inference with a population dynamics foundation model},author={Agarwal, Mohit and Sun, Mimi and Kamath, Chaitanya and Muslim, Arbaaz and Sarker, Prithul and Paul, Joydeep and Yee, Hector and Sieniek, Marcin and Jablonski, Kim and Vispute, Swapnil and others},journal={arXiv preprint arXiv:2411.07207},year={2024}}

@inproceedings{klemmer2025satclip,title={{SatCLIP}: Global, general-purpose location embeddings with satellite imagery},author={Klemmer, Konstantin and Rolf, Esther and Robinson, Caleb and Mackey, Lester and Ru{\ss}wurm, Marc},booktitle={Proc. AAAI Conference on Artificial Intelligence},year={2025}}

@article{tobler1970,title={A computer movie simulating urban growth in the {Detroit} region},author={Tobler, Waldo R.},journal={Economic Geography},volume={46},number={sup1},pages={234--240},year={1970}}

@inproceedings{shepard1968,title={A two-dimensional interpolation function for irregularly-spaced data},author={Shepard, Donald},booktitle={Proc. 23rd ACM National Conference},pages={517--524},year={1968}}

@article{cover1967,title={Nearest neighbor pattern classification},author={Cover, Thomas and Hart, Peter},journal={IEEE Transactions on Information Theory},volume={13},number={1},pages={21--27},year={1967}}

@article{nadaraya1964,title={On estimating regression},author={Nadaraya, Elizbar A.},journal={Theory of Probability \& Its Applications},volume={9},number={1},pages={141--142},year={1964}}

@book{rasmussen2006,title={{Gaussian} Processes for Machine Learning},author={Rasmussen, Carl Edward and Williams, Christopher K. I.},publisher={MIT Press},year={2006}}

@inproceedings{appleby2020kcn,title={Kriging convolutional networks},author={Appleby, Gabriel and Liu, Linfeng and Liu, Li-Ping},booktitle={Proc. AAAI Conference on Artificial Intelligence},year={2020}}

@inproceedings{wu2021ignnk,title={Inductive graph neural networks for spatiotemporal kriging},author={Wu, Yuankai and Zhuang, Dingyi and Labbe, Aurelie and Sun, Lijun},booktitle={Proc. AAAI Conference on Artificial Intelligence},year={2021}}

@inproceedings{klemmer2023pegnn,title={Positional encoder graph neural networks for geographic data},author={Klemmer, Konstantin and Safir, Nathan S. and Neill, Daniel B.},booktitle={Proc. AISTATS, PMLR 206},pages={1379--1389},year={2023}}

@inproceedings{devlin2019bert,title={{BERT}: Pre-training of deep bidirectional transformers for language understanding},author={Devlin, Jacob and Chang, Ming-Wei and Lee, Kenton and Toutanova, Kristina},booktitle={Proc. NAACL-HLT},pages={4171--4186},year={2019}}

@inproceedings{he2022mae,title={Masked autoencoders are scalable vision learners},author={He, Kaiming and Chen, Xinlei and Xie, Saining and Li, Yanghao and Doll{\'a}r, Piotr and Girshick, Ross},booktitle={Proc. IEEE/CVF CVPR},pages={16000--16009},year={2022}}

@inproceedings{hou2022graphmae,title={{GraphMAE}: Self-supervised masked graph autoencoders},author={Hou, Zhenyu and Liu, Xiao and Cen, Yukuo and Dong, Yuxiao and Yang, Hongxia and Wang, Chunjie and Tang, Jie},booktitle={Proc. 28th ACM SIGKDD},pages={594--604},year={2022}}

@inproceedings{wu2019sgc,title={Simplifying graph convolutional networks},author={Wu, Felix and Souza, Amauri and Zhang, Tianyi and Fifty, Christopher and Yu, Tao and Weinberger, Kilian},booktitle={Proc. ICML},pages={6861--6871},year={2019}}

@inproceedings{velickovic2019dgi,title={Deep graph infomax},author={Veli{\v{c}}kovi{\'c}, Petar and Fedus, William and Hamilton, William L. and Li{\`o}, Pietro and Bengio, Yoshua and Hjelm, R. Devon},booktitle={Proc. ICLR},year={2019}}

@article{roberts2017blocking,title={Cross-validation strategies for data with temporal, spatial, hierarchical, or phylogenetic structure},author={Roberts, David R. and Bahn, Volker and Ciuti, Simone and Boyce, Mark S. and Elith, Jane and Guillera-Arroita, Gurutzeta and Hauenstein, Severin and Lahoz-Monfort, Jos{\'e} J. and Schr{\"o}der, Boris and Thuiller, Wilfried and others},journal={Ecography},volume={40},number={8},pages={913--929},year={2017}}

@inproceedings{hamilton2017sage,title={Inductive representation learning on large graphs},author={Hamilton, William L. and Ying, Rex and Leskovec, Jure},booktitle={Proc. NeurIPS},year={2017}}

@article{fey2019pyg,title={Fast graph representation learning with {PyTorch Geometric}},author={Fey, Matthias and Lenssen, Jan Eric},journal={arXiv preprint arXiv:1903.02428},year={2019}}

@article{ekle2024survey,title={Anomaly detection in dynamic graphs: A comprehensive survey},author={Ekle, Ocheme Anthony and Eberle, William},journal={ACM Transactions on Knowledge Discovery from Data},volume={18},number={8},pages={192:1--192:44},year={2024}}

@inproceedings{ekle2024decayrank,title={Dynamic {PageRank} with decay: A modified approach for node anomaly detection in evolving graph streams},author={Ekle, Ocheme Anthony and Eberle, William},booktitle={Proc. International FLAIRS Conference},volume={37},year={2024}}

@article{ekle2025adaptive,title={Adaptive {DecayRank}: Real-time anomaly detection in dynamic graphs with {Bayesian} {PageRank} updates},author={Ekle, Ocheme Anthony and Eberle, William and Christopher, Jared},journal={Applied Sciences},volume={15},number={6},pages={3360},year={2025}}

@inproceedings{ekle2025graphsketch,title={{Adaptive-GraphSketch}: Real-time edge anomaly detection via multi-layer tensor sketching and temporal decay},author={Ekle, Ocheme Anthony and Eberle, William},booktitle={Proc. IEEE International Conference on Knowledge Graphs (ICKG)},year={2025}}
\end{document}